\documentclass[10pt, conference]{IEEEtran}
\IEEEoverridecommandlockouts
\usepackage{cite}
\usepackage{amsmath,amssymb,amsfonts}
\usepackage{algorithmic}
\usepackage{textcomp}
\def\BibTeX{{\rm B\kern-.05em{\sc i\kern-.025em b}\kern-.08em
    T\kern-.1667em\lower.7ex\hbox{E}\kern-.125emX}}
    
\usepackage{booktabs}
\usepackage{multirow} 
\usepackage{pifont}
\usepackage{graphicx}
\usepackage{makecell}
\usepackage{adjustbox}
\usepackage{forest}
\usepackage{subcaption}
\usepackage{wrapfig}
\usepackage{tablefootnote}
\usepackage{threeparttable}
\usepackage{xspace}
\usepackage{array}

\usepackage{colortbl}
\usepackage{color}
\usepackage{xcolor}
\usepackage{makecell}
\usepackage{enumitem}
\usepackage{threeparttable}
\usepackage{balance}

\usepackage{hyperref}
\hypersetup{colorlinks = true,
	linkcolor = black,
	urlcolor = black,
	citecolor = black} 

\definecolor{tabletitle}{HTML}{E5DBF8} 
\definecolor{lightblue}{HTML}{DAE8FC}
\definecolor{lb}{HTML}{DAE8FC}
\definecolor{bg}{HTML}{E7E6FC}
\colorlet{highlight}{bg}

\definecolor{checkgreen}{HTML}{009900}
\definecolor{crossred}{HTML}{CC0000}

\newcommand{\up}[1]{\textcolor{crossred}{\,\textuparrow #1\%}}
\newcommand{\down}[1]{\textcolor{checkgreen}{\,\textdownarrow #1\%}}

\newcommand{\plusabs}[1]{\textcolor{crossred}{\,+#1}}

\usepackage{mdframed}
\newcounter{rq} 
\newcommand{\answerRQ}[1]{\refstepcounter{rq}
\vspace{1mm}
\begin{mdframed}[linecolor=gray,roundcorner=12pt,backgroundcolor=gray!15,linewidth=3pt,innerleftmargin=2pt, 
leftmargin=0cm, rightmargin=0cm, topline=false, bottomline=false, rightline=false]
\textbf{RQ\arabic{rq} Summary:} #1
\end{mdframed}
\vspace{1mm}
}

\newcommand{\processdefect}[1]{process defect#1\xspace}

\newcommand{\ProcessDefect}[1]{Process Defect#1\xspace}
\newcommand{\processcontrol}[1]{process intervention#1\xspace}

\newcommand{\ProcessControl}[1]{Process Intervention#1\xspace}

\newcommand{\controller}[1]{intervener#1\xspace}
\newcommand{\Controller}[1]{Intervener#1\xspace}
\newcommand{\remediation}[1]{remediation#1\xspace}
\newcommand{\Remediation}[1]{Remediation#1\xspace}
\newcommand{\trajagent}{\textsc{ProcPilot}\xspace}

\newcommand{\appname}{\textsc{ProcPilot}\xspace}

\usepackage{microtype}
\begin{document}

\title{
Runtime Intervention for Reliable Coding Agents
}

\author{%
  \IEEEauthorblockN{%
    Zhonghao Jiang\IEEEauthorrefmark{1},
    Haoye Wang\IEEEauthorrefmark{3},
    Jiakun Liu\IEEEauthorrefmark{4},
    Meng Yan\IEEEauthorrefmark{5},
    David Lo\IEEEauthorrefmark{6},
    Zhongxin Liu\IEEEauthorrefmark{1}\IEEEauthorrefmark{2}%
  }%
  \IEEEauthorblockA{\footnotesize\IEEEauthorrefmark{1}College of Computer Science and Technology, Zhejiang University, Hangzhou, China\\
  }
  \IEEEauthorblockA{\footnotesize\IEEEauthorrefmark{3}School of Computer and Computing Science, Hangzhou City University, Hangzhou, China\\
  }
  \IEEEauthorblockA{\footnotesize\IEEEauthorrefmark{4}Faculty of Computing, Harbin Institute of Technology, Harbin, China\\
  }
  \IEEEauthorblockA{\footnotesize\IEEEauthorrefmark{5}School of Big Data and Software Engineering, Chongqing University, Chongqing, China\\
  }
  \IEEEauthorblockA{\footnotesize\IEEEauthorrefmark{6}School of Computing and Information Systems, Singapore Management University, Singapore\\
  \{zhonghao.j, liu\_zx\}@zju.edu.cn, 
  wanghaoye@hzcu.edu.cn, jiakunliu@hit.edu.cn, mengy@cqu.edu.cn, davidlo@smu.edu.sg
  }
  \thanks{\IEEEauthorrefmark{2} Corresponding author.}
}

\maketitle

\begin{abstract}
Large language model-based coding agents resolve repository-level software engineering tasks through long-horizon autonomous execution. 
During such executions, they are prone to some process defects that undermine both task resolution and the value of the resulting trajectories as training data.
Process intervention can mitigate such defects by affecting agents' following actions during rollout.
Human developers already provide such interventions at runtime, but manual intervention is difficult to scale.
To automate and scale it, we can introduce dedicated sub-agents to monitor the rollout, diagnose process defects, and perform remediations.
Such remediations should not only effectively change the agents' subsequent trajectory, but also preserve the rollout as a valid single-agent trajectory.
A straightforward remediation is to inject a guidance prompt that points out the defect and suggests corrective actions.
However, such prompt-level remediation only weakly constrains future behavior and introduces external supervisory reasoning that a single agent cannot naturally produce from its own interaction history, thereby neither effectively correcting the rollout nor preserving its compatibility with single-agent training and inference.

To address such challenges, we propose \appname, a runtime process intervention framework for coding agents.
\appname introduces pluggable intervention-oriented sub-agents, termed \textit{interveners}, to achieve a triggering--diagnosis--remediation process.
It performs remediation through direct trajectory edits, agent-visible action injection, and workspace restoration, so that the actual repository state remains aligned with the edited trajectory.
We instantiate \appname with three interveners to handle three representative process defects, including redundant exploration, goal drift, and unvalidated submission.
Extensive experiments on SWE-bench Verified and SWE-bench Pro show that \appname helps advanced open-source and closed-source models improve their resolution rates by 5.73\%--17.39\%.
Moreover, trajectories sampled under \appname provide stronger training supervision, improving fine-tuned student models by 10.43\%--32.26\% and 30.00\%--100.00\% in resolution rate on the two benchmarks, respectively.
\end{abstract}

\section{Introduction}

Large language model (LLM)-based coding agents~\cite{SWEAgent, openhands, jiang2025agentic} are reshaping automated software engineering (SE). 
Unlike traditional single-turn code completion~\cite{rlcoder, aligncoder, repocoder} or function-level code generation~\cite{gao2025seer, fan2025fait}, coding agents can perform multi-turn interactions within real-world code repositories: retrieving context, modifying files, executing commands, and iteratively refining their solutions to complete repository-level tasks such as bug fixing~\cite{swebench, swebenchverified, SWEbenchPro} and feature implementation~\cite{FEABench, featurebench, nocode-bench}. 
The core characteristic of such agents is long-horizon autonomous execution~\cite{liu2024large, AutoCodeRover, wang2025agents}, where an agent should translate a natural-language-based task into a sequence of interdependent actions within a continuously evolving workspace.

However, repository-level SE tasks are typically characterized by sparse feedback~\cite{patchdiff, swebench}  (i.e., a reliable correctness signal arrives only after the complete patch is executed against the test suite), strong state dependence~\cite{bairi2024codeplan, liu2024repobench}, and long-chain decision-making~\cite{SWE-EVO, SWEbenchPro}. 
These characteristics could make agents prone to \processdefect{s}~\cite{cemri2026multi, zhu2025llm, cao2026beyond}.
For example, \textit{redundant exploration} repeatedly searches or revisits irrelevant parts of the codebase, consuming the context window and introducing noise~\cite{Swe-context-bench}; \textit{goal drift} lets incorrect assumptions formed early in the execution persist and steer subsequent code search and modification away from the original task~\cite{TRAJEVAL}; and \textit{unvalidated submission} delivers locally plausible changes whose side effects are difficult to detect~\cite{Utboost, patchdiff}.
Even more, the training of coding agents increasingly relies on real~\cite{SWE-rebench} or synthetic~\cite{SWE-smith} interaction trajectories as supervision signals.
These \processdefect{s} not only affect the success of individual tasks, but also reduce the value of training data for coding agents~\cite{xiong2024watch, ding2026agenther, patchdiff}. 
This is because even when the final patch passes the tests, \processdefect{s} can affect these trajectories~\cite{traj_empirical, ding2026agenther}, undermining the supervision signal used for training.
Addressing such defects, therefore, requires interventions over the agent's rollout process, which we refer to as \processcontrol{}~\cite{cemri2026multi, zhu2025llm, cao2026beyond}.

As coding agents take on more software engineering work, human involvement is increasingly shifting from direct code authoring to supervising the agentic development process~\cite{klemmer2024using, liang2024large, swe-chat}. 
Recent empirical studies~\cite{swe-chat, tang2026coding, vella2026impact} on real-world coding-agent usage show that users frequently intervene in agent outputs through corrections, failure feedback, and interruptions, suggesting that \processcontrol{} has become a common operation in human-agent collaboration for SE.
However, manual \processcontrol{} requires continuous human attention and is difficult to scale to large-scale deployment and batch trajectory production.

To automate and scale such \processcontrol{}, a straightforward method is to introduce dedicated sub-agents that perform these interventions in place of the human supervisor, monitoring the rollout and acting in real time. 
Specifically, a sub-agent should decide when to step in (trigger), check whether something has gone wrong (diagnosis), and apply a correction (remediation).
Among these stages, the \remediation{} in the \processcontrol{} is supposed to satisfy the following requirements:
\textbf{\ding{182} (Effective remediation):  
The remediation should effectively change the subsequent trajectory of the agent. }
A straightforward way to perform the remediation is to inject a guidance user prompt that explains the current \processdefect{} and suggests next actions.
However, such prompt-level corrections depend on the instruction-following of the agent, which can be brittle over long horizons.
For example, the agent may acknowledge the feedback but continue along the same faulty path, leaving the defect unresolved~\cite{kamoi2024can, jiang2026feedback}.
\textbf{\ding{183} (Natural remediation):
The remediation should also preserve the rollout as a valid single-agent trajectory.}
This indicates that \processcontrol{} should assure the \textbf{trainability} of the trajectory, i.e., the trajectory should be compatible with the single-agent format used for training and inference.
If a correction is inserted as an auxiliary \controller{} message, it may introduce reasoning content that a single agent cannot naturally produce from its own interaction history, causing the subsequent actions to depend on supervision unavailable at inference time and thus leading to a train--test mismatch.
In addition, after the execution of the process defect, the state of the repository is not as expected.
Therefore, to maintain the naturalness of the trajectory, the \processcontrol{} also should assure the \textbf{state consistency}, i.e., agreement between the recorded action history and the actual workspace state.
If a trajectory is edited while the workspace remains in a state produced by the original, now-deleted actions, the recorded action sequence no longer matches the actual repository state. 
The agent may then continue editing a codebase that is inconsistent with its visible history steps.
Therefore, a practical framework should enforce corrections while keeping the resulting trajectory naturally samplable and synchronized with the environment.

To address such challenges, we propose \appname, a runtime \processcontrol{} framework for coding agents. 
\appname introduces pluggable intervention-oriented sub-agents, termed \textit{\controller{s}}, which monitor agent rollouts and intervene when \processdefect{s} arise.  
Each \controller{} operationalizes the triggering--diagnosis--\remediation{} process through four components: \textit{trigger policy}, \textit{state diagnosis}, \textit{\remediation{} generation}, and \textit{state transition}. 
The \textit{trigger policy} determines when the \controller{} should inspect the rollout, either at fixed intervals or upon specific events. 
\textit{State diagnosis} examines the current execution state with an LLM to decide whether a target \processdefect{} is present. 
Once a defect is detected, \textit{\remediation{} generation} produces a remediation action as a direct trajectory edit rather than an appended prompt (for \textbf{effectiveness}), making the remediation more enforceable and keeping it in the main agent’s native action space (for \textbf{trainability}). 
Finally, \textit{state transition} applies the edit to the main agent's execution state and restores the workspace so that the actual repository state remains aligned with the edited trajectory (for \textbf{state consistency}).

Based on prior empirical studies of coding agent trajectories~\cite{traj_empirical, majgaonkar2025understanding, chen2025beyond, liu2025empirical}, we instantiate \appname with three \controller{s} targeting the three prevalent and representative \processdefect{s}: \textit{TrajReducer} compacts redundant exploration~\cite{wink, traj_empirical, majgaonkar2025understanding} into a cleaner working context, \textit{GoalMaintainer} steers the rollout back on track upon goal drift~\cite{wink, chen2025beyond, liu2025empirical}, and \textit{PatchReviewer} guards against unvalidated submission~\cite{traj_empirical, liu2025empirical} through a process-level review before patch delivery.

To evaluate \appname, we conduct experiments with two open-source models, Devstral-Small-24B~\cite{devstal_small} and Qwen3.6-27B~\cite{yang2025qwen3}, as well as two frontier closed-source models, GPT-5.4 and Claude-4.6-Sonnet.
For inference-time effectiveness, \appname helps the backbone models improve their resolution rate by 5.73\%--17.39\% on SWE-bench Verified~\cite{swebenchverified} and SWE-bench Pro~\cite{SWEbenchPro}, with consistent gains across both the open-source and frontier closed-source models.
For training utility, student models (i.e., Qwen3-4B/8B/14B) fine-tuned on trajectories sampled under \appname consistently outperform those trained on vanilla trajectories across three student scales, with 10.43\%--32.26\% and 30.00\%--100.00\% improvements on the two benchmarks, respectively.
Notably, fine-tuned on only 4.2k \appname trajectories, \appname-14B resolves 44.8\% of SWE-bench Verified instances, a 397.8\% relative improvement over the base Qwen3-14B (9.0\%), and further reaches 51.8\% with test-time scaling.

In summary, our main contributions are as follows:
\begin{itemize}[left=0pt, topsep=0em]
    \item We propose \appname, a runtime \processcontrol{} framework with pluggable \controller{s} for diverse \processdefect{s}, achieving effective and natural remediation through direct agent-trajectory editing and workspace restoration.

    \item We instantiate \appname with three \controller{s}, handling three \processdefect{s} identified by prior works~\cite{traj_empirical}.

    \item We train \appname-8B/14B on only 4.2k high-quality \appname trajectories, reaching 33.2\%/44.8\% on SWE-bench Verified, a 654.5\%/397.8\% gain over base models.

    \item We conduct extensive experiments on SWE-bench Verified and SWE-bench Pro, showing that \appname improves inference-time resolution rates by 5.73\%--17.39\% and the performance of trained students by 10.43\%--100.00\%.
    
\end{itemize}

\section{Background and Motivation}

\begin{figure*}[t]
    \centering
    \includegraphics[width=0.95\linewidth]{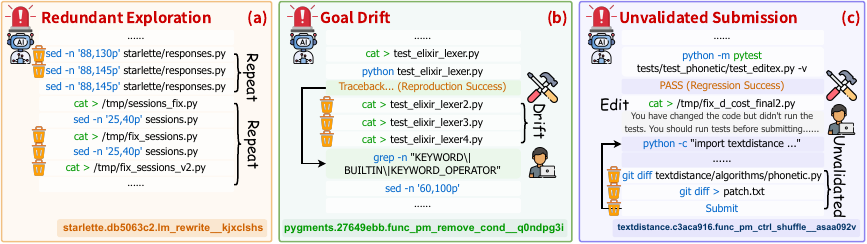}
    \caption{Three representative \processdefect{s} and the corresponding \processcontrol{s}.}
    \label{fig:motivating_example}
\end{figure*}

\subsection{Agent Trajectories}

A ReAct-style~\cite{yao2023react} agent trajectory records the multi-step interaction process through which an agent solves a task in an external environment. 
Given a coding task $x$ and a repository $R$, the coding agent iteratively reasons over its current context, executes actions in the repository, receives corresponding observations, and eventually produces a patch $y$ as the final output. 
Formally, a trajectory $\tau$ can be written as
\[
\tau =
\bigl\langle
x,
\underbrace{a_1, o_1}_{z_1},
\ldots,
\underbrace{a_T, o_T}_{z_T},
y
\bigr\rangle
\]
where $a_t$ denotes the action executed by the agent at step $t$, $o_t$ denotes the corresponding observation returned by the repository environment, and $z_t=\langle a_t,o_t \rangle$ represents the step-level interaction record.
Meanwhile, each step-level interaction record $z_t$ is associated with a repository workspace state $\omega_t$, since the $a_t$ may create/edit/delete the files in the repository, denoted as
\(
\Omega = \langle \omega_1, \ldots, \omega_T \rangle.
\)
In coding tasks, actions may include inspecting code, editing files, running commands, and executing tests, while observations include file contents, command outputs, error traces, test results, etc.

\subsection{\ProcessDefect{s}}

While the final patch $y$ provides a task-level outcome, it does not reveal how the agent arrived at the solution. 
In practice, failed patches often arise from defects in the intermediate reasoning process rather than from the final edit alone~\cite{traj_empirical, majgaonkar2025understanding, wink, chen2025beyond, liu2025empirical}. 
We refer to such undesirable intermediate behaviors as agent \emph{\processdefect{s}}. 
An agent \processdefect{} is a trajectory-level issue that occurs during the rollout and diverts the agent from an effective solution path.
Process defects can appear in different forms. 
For example, an agent may inspect irrelevant files, repeatedly execute uninformative commands, or fail to verify the patch with appropriate tests. 
These defects are reflected in the sequence of interaction records $z_t$ and may accumulate over time, eventually leading to an incorrect or incomplete patch.

Prior empirical studies~\cite{traj_empirical, majgaonkar2025understanding, chen2025beyond, liu2025empirical} of coding-agent trajectories report that such \processdefect{s} are widespread in long-horizon repository-level tasks and are strongly correlated with failed rollouts.
Among them, three are the most common and representative.
\textit{Redundant exploration} refers to inspecting irrelevant files or repeated execution of uninformative commands. It can make failed trajectories far longer than successful ones, with up to $3.5\times$ more interaction steps that consume the context window without progress~\cite{liu2025empirical, majgaonkar2025understanding, traj_empirical}.
\textit{Goal drift} refers to a gradual departure from the intended objective. It can trap agents in unproductive loops, causing them to devote substantial effort to incorrect solution paths~\cite{liu2025empirical, majgaonkar2025understanding}.
\textit{Unvalidated submission}, the failure to verify the patch with appropriate tests, leads agents to misread results and prematurely submit patches that still contain critical bugs~\cite{traj_empirical, chen2025beyond, liu2025empirical}.
To illustrate how these defects manifest in practice, we present a concrete case for each \processdefect{}, shown in Figure~\ref{fig:motivating_example}.

\textbf{\textit{Redundant Exploration.}}
Figure~\ref{fig:motivating_example}(a) shows a failed trajectory from the \texttt{starlette} project.
The agent repeatedly inspects the same regions of \texttt{responses.py} and \texttt{sessions.py} and keeps creating near-duplicate fix files such as \texttt{sessions\_fix.py} and \texttt{fix\_sessions.py}.
It thus alternates between nearly identical inspection and patch attempts, forming a low-information loop that consumes steps without approaching a fix.

\textbf{\textit{Goal Drift.}}
Figure~\ref{fig:motivating_example}(b) shows a failed trajectory from \texttt{pygments}.
The agent first creates and runs a reproduction script, and the execution result already indicates a successful reproduction of the issue.
At this point, an effective rollout should transition from reproduction to localization or code editing.
However, the agent continues to create additional reproduction scripts (e.g.,  \texttt{test\_elixir\_lexer2.py}), without moving toward the relevant source modification.
The trajectory thus remains trapped in the reproduction stage even after the reproduction goal has been achieved, leading to goal drift from issue resolution.

\textbf{\textit{Unvalidated Submission.}}
Figure~\ref{fig:motivating_example}(c) shows a failed trajectory from \texttt{textdistance}.
The agent edits \texttt{phonetic.py} and runs the regression tests in \texttt{test\_editex.py}, which pass. It then performs an additional edit and submits the patch without rerunning the test.
As a result, the delivered patch is not the version that the passing test actually validated.

\subsection{Motivating Example}

Consider the unvalidated submission defect in Figure~\ref{fig:motivating_example}(c), where the agent makes one final code edit but submits the patch without rerunning the test.
Upon detecting this situation, a \controller{} should steer the process toward validating the current edits.

A straightforward remediation is to append a guidance prompt to the agent's message list, stating that ``\textit{You should run tests before submitting}''.
However, prompt-level remediation is neither effective nor stable because it depends on the backbone agent's instruction-following behavior, which can be brittle in long-horizon interactions~\cite{kamoi2024can, jiang2026feedback}.
The agent may disregard the reminder, run an unrelated test, or acknowledge the instruction without changing its subsequent behavior, leaving the detected \processdefect{} unresolved.
Moreover, such an \controller{} utterance introduces a multi-agent interaction pattern that is absent from ordinary single-agent rollouts, thereby reducing trajectory trainability by mismatching the format encountered at inference time.

These limitations motivate remediation through directly \emph{editing the agent's trajectory} rather than prompt appending.
Instead of merely asking the agent to act, the \controller{} writes the action into the recorded history, as if the agent itself had produced it.
For example, the \controller{} can delete the previous submission step and insert a validation command, such as \texttt{python -c "import ..."} after the final edit.
The agent then receives the resulting observation and proceeds from a trajectory that contains a revalidation before delivery.
Because the intervention remains within the main agent's action space, it both enforces the remediation and preserves the rollout as a single-agent trajectory.

\begin{figure*}[t]
    \centering
    \includegraphics[width=0.9\linewidth]{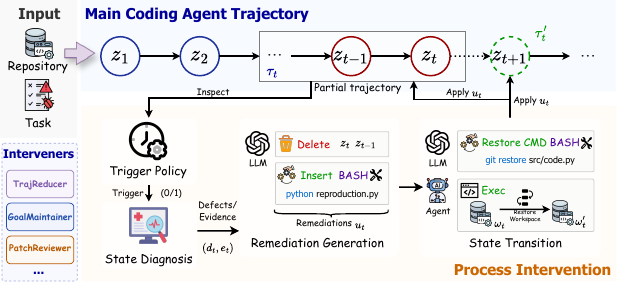}
    \caption{Overview of \appname.}
    \label{fig:overview}
\end{figure*}

However, editing a trajectory can invalidate the correspondence between its recorded history and the repository state.
For instance, the deleted submission step may have executed \texttt{git diff > patch.txt}, thereby writing \texttt{patch.txt} into the workspace.
Once that step is removed from the trajectory, this leftover file no longer corresponds to any visible action, leading to inconsistencies between the repository state and the modified trajectory.
The \controller{} must therefore remove \texttt{patch.txt} from the workspace together with the trajectory edit, thereby preserving state consistency.

Inspired by this observation, we design specialized \controller{s} that detect \processdefect{s} and remediate them through workspace-synchronized trajectory edits during rollout, recovering the agent before a defect becomes a final failure.

\section{Approach}

\subsection{\appname: Runtime \ProcessControl{} Framework}

\subsubsection{Overview}

To mitigate \processdefect{s} during long-horizon coding-agent execution, we propose \appname, a runtime \processcontrol{} framework that monitors, diagnoses, and intervenes in agent trajectories. 
\appname aims to transform \processcontrol{} from an ad-hoc human practice into a modular runtime mechanism, as shown in Figure~\ref{fig:overview}.

Given a task $x$ and a repository environment $R$, the main coding agent incrementally produces a trajectory
$
\tau_t =
\langle
x,
z_1,\ldots,z_t
\rangle,
$
where $z_t$ denotes the interaction record at step $t$.
At runtime, \appname treats the current partial trajectory $\tau_t$ as the execution state of the main agent and introduces a collection of \controller{s} $\mathcal{C}=\{C_1,\ldots, C_n\}$ to supervise the rollout.
Each \controller{} targets a specific type of \processdefect{} and is formalized as a four-tuple:
\begin{equation}
    C=(\pi,\mathcal{D},\mathcal{G},\mathcal{T}),
\end{equation}
where $\pi$ denotes the trigger policy, $\mathcal{D}$ is the state diagnosis function, $\mathcal{G}$ is the \remediation{} generation function, and $\mathcal{T}$ is the state transition function.

The four components form a closed-loop procedure: an \controller{} first determines when to inspect the rollout, diagnoses whether a target defect has emerged, generates a corrective \remediation{} if needed, and finally applies it to produce a corrected state from which the main agent resumes. 
We detail each component as follows.

\subsubsection{Trigger Policy}

The trigger policy determines when an \controller{} should inspect the current rollout.
Since invoking \controller{s} at every step may introduce unnecessary overhead, \appname uses trigger policies to select potential intervention points during the rollout.
Formally, for an \controller{} $C$, the trigger policy is defined as
\begin{equation}
\pi(\tau_t) \in \{0,1\},
\end{equation}
where $\pi(\tau_t)$ indicates whether the \controller{} should inspect the current trajectory state or the main agent continues execution without invoking the \controller{}.

In \appname, we instantiate two types of trigger policies: interval-based triggering and event-based triggering.
Interval-based triggering activates an \controller{} every fixed number of rollout steps or when the accumulated trajectory context reaches a predefined threshold.
This policy is suitable for \processdefect{s} that accumulate gradually during execution, such as redundant exploration.
Event-based triggering activates an \controller{} when the rollout reaches a predefined event associated with a high-risk decision.
This policy is suitable for defects tied to a specific event in the rollout, such as an unvalidated submission.
By using these trigger policies, \appname separates the decision of when to inspect from the diagnosis of whether a defect exists, reducing unnecessary inspections while still covering critical intervention points.

\subsubsection{State Diagnosis}

Once an \controller{} is triggered, the state diagnosis function determines whether the current trajectory state contains the target \processdefect{}.
For an \controller{} $C$, the diagnosis function is defined as
\begin{equation}
\mathcal{D}(\tau_t) \rightarrow (d_t, e_t),
\end{equation}
where $d_t \in \{0, 1\}$ indicates whether the target defect is detected, and $e_t$ denotes the supporting evidence (i.e., a summary text) extracted from $\tau_t$.

The diagnosis function operates on the partial trajectory (e.g., the most recent several steps) because \processdefect{s} are reflected in the interaction history.
If no target defect is detected, the \controller{} produces no \remediation{} and returns control to the main agent.

\begin{table*}[t]
\centering
\caption{Instantiations of \controller{s} in \appname.}
\label{tab:controllers}
\begin{adjustbox}{width=\textwidth}
\begin{tabular}{lcccc}
\toprule
& \textbf{Trigger $\pi$}
& \textbf{Diagnosis $\mathcal{D}$}
& \textbf{Remediation $\mathcal{G}$}
& \textbf{Transition $\mathcal{T}$} \\
\midrule
\textit{TrajReducer}
& Step interval
& LLM judge: redundant records in window
& Pruning instruction
& Remove redundant steps \\
\textit{GoalMaintainer}
& Step interval
& LLM judge: drift + deviation point
& Trim to deviation + redirecting action
& Trim trajectory; append action \\
\textit{PatchReviewer}
& Pre-submission event
& LLM judge: validation gap
& Validation command + optional trim
& Block submission; inject command \\
\bottomrule
\end{tabular}
\end{adjustbox}
\end{table*}

\subsubsection{\Remediation{} Generation}

When state diagnosis identifies a \processdefect{}, the \remediation{} generation function produces actions to steer the current trajectory.
For an \controller{} $C$, the \remediation{} generation function is defined as
\begin{equation}
\mathcal{G}(\tau_t,d_t, e_t) \rightarrow u_t,
\end{equation}
where $u_t$ is the generated \remediation{} conditioned on the current trajectory state $\tau_t$, the defect decision $d_t$, and the supporting evidence $e_t$.
The generated \remediation{} may include two types of operations.
First, runtime-only trajectory edits modify the recorded trajectory, such as removing defective or redundant steps.
Second, agent-visible recovery or validation actions are inserted into the trajectory and executed through the same rollout interface used by the main agent.
Accordingly, $u_t$ specifies the required trajectory edit, when needed, as well as the agent-visible action to be executed next.

\subsubsection{State Transition}

The state transition function applies the generated \remediation{} to the current execution state and determines how the main agent resumes its rollout.
Given a trajectory state $\tau_t$, a repository workspace state $\omega_t$, and a \remediation{} $u_t$, the transition function produces a corrected execution state:
\begin{equation}
    (\tau'_t,\omega'_t) = \mathcal{T}(\tau_t,\omega_t,u_t)
\end{equation}
The corrected trajectory state $\tau'_t$ becomes the new context from which the main agent continues execution, while $\omega'_t$ denotes the corresponding repository state.
Thus, the \remediation{} affects not only the agent's next action, but also the information and constraints available in subsequent steps.

State transition must handle both the trajectory context and the repository workspace.
When a \remediation{} removes or trims trajectory steps that may have already modified the workspace, context editing alone is insufficient because stale filesystem side effects may remain.
Therefore, before applying such a trajectory edit, \appname requires the LLM to generate a restore command $r_t$ that rolls the repository back to the state implied by the retained trajectory prefix.
The runtime executes $r_t$ silently, before exposing any recovery or validation action to the main agent, and $r_t$ is not appended as an agent-visible rollout step.
After the workspace is restored, $\mathcal{T}$ applies the trajectory edit instruction $u_t$ to obtain $\tau'_t$.
Together, the silent restore command and trajectory edit keep $\omega'_t$ consistent with $\tau'_t$, allowing the main agent to resume from the corrected state rather than from the original defective trajectory.
By intervening before rollout completion, \appname prevents defective execution processes from propagating into final failures.

Because each \remediation{} stays within the main agent's native action space and the workspace is restored to match the edited trajectory, the corrected rollout $\tau'_t$ remains a valid single-agent trajectory, consistent with the repository state and free of any \controller{}-specified messages.  
Such a rollout not only yields a corrected solution to the task at inference time, but also can be directly reused as fine-tuning data.

\subsection{Instantiating \Controller{s}}

We instantiate \appname with three \controller{s}, each targeting one representative \processdefect{} identified in prior empirical studies~\cite{traj_empirical, majgaonkar2025understanding, chen2025beyond, liu2025empirical}: redundant exploration, goal drift, and unvalidated submission.
Table~\ref{tab:controllers} summarizes the four components of each \controller{}.
All three \controller{s} share the general state-transition mechanism described above (a silent workspace restore followed by applying the trajectory edit $u_t$); we therefore focus on each \controller{'s} trigger policy $\pi$, diagnosis function $\mathcal{D}$, and \remediation{} $\mathcal{G}$, while noting the \controller{}-specific edit that $\mathcal{T}$ applies.

\subsubsection{TrajReducer}

\textit{TrajReducer} targets redundant exploration, where the agent repeatedly inspects low-value contexts, executes uninformative commands, or follows exploration paths superseded by later progress.
It is triggered at fixed step intervals.
Over the most recent $N$ steps, $\mathcal{D}$ uses an LLM judge to identify interaction records that are redundant with respect to the current execution state.
When redundancy is detected, $\mathcal{G}$ emits a pruning instruction that removes only these low-value steps while retaining those that carry key information. $\mathcal{T}$ then deletes the selected steps from the trajectory context.

\subsubsection{GoalMaintainer}

\textit{GoalMaintainer} targets goal drift, in which the agent's recent actions become inconsistent with the original task objective, or the agent remains trapped in an already-completed stage.
It is also triggered at fixed rollout-step intervals.
$\mathcal{D}$ uses an LLM judge to check whether recent execution still reflects valid task-solving progress, including codebase analysis, issue reproduction, code modification, and validation. 
When it identifies a deviation, it locates the deviation point at which the trajectory begins to depart from the task-relevant path.
Conditioned on the objective and the pre-drift context, $\mathcal{G}$ trims the trajectory back to that point and appends a recovery-and-redirection action from the main agent's action space, so the agent resumes from a state whose visible context and workspace both match the task-aligned prefix.

\subsubsection{PatchReviewer}

\textit{PatchReviewer} targets unvalidated submissions, in which the agent submits a patch without sufficient validation evidence or submits a version that differs from the one it validated.
Unlike the other two \controller{s}, it is triggered by a pre-submission event.
Whenever the main agent issues a submit action, $\mathcal{D}$ reviews the submitted patch and recent execution history to determine whether the submission is backed by appropriate validation and remains procedurally valid.
When it detects a validation gap, $\mathcal{G}$ blocks the pending submission, removes premature submission steps when necessary, and injects a validation command tailored to the diagnosed gap.
The main agent then validates the current patch and can submit again. 

The detailed implementation and prompt templates can be found in our replication package.

\section{Experiment Setup}

\subsection{Research Questions}

\begin{itemize}[left=0pt, topsep=0em]
    \item \textbf{RQ1. Effectiveness}: Does \appname achieve stronger inference-time performance?

    \item \textbf{RQ2. Ablation}: How do the key components of \appname contribute to its overall effectiveness?

    \item \textbf{RQ3. Training Utility}: How effective are the trajectories sampled under \appname for training coding agents?

\end{itemize}

\subsection{Benchmark \& Datasets}

Following prior work~\cite{SWEAgent, agentless, openhands, SWE-Fuse, Swe-minisandbox, live-swe-agent}, we mainly evaluate the inference-time performance of \appname on SWE-bench Verified~\cite{swebenchverified} and SWE-bench Pro~\cite{SWEbenchPro}, two widely used benchmarks for real-world issue resolution.
To evaluate the trajectory-level training utility of \appname, we use SWE-smith~\cite{SWE-smith}, a SWE-bench-like synthetic dataset, to sample agent trajectories and train downstream coding agents.

\begin{itemize}[left=0pt, topsep=0em]
    
    \item \textbf{SWE-bench Verified} is a 500-instance human-validated subset of SWE-bench~\cite{swebench} for real-world GitHub issue resolution.
    It manually removes instances with underspecified descriptions or overly specific test cases.

    \item \textbf{SWE-bench Pro} contains 731 instances from diverse repositories and programming languages, reflecting realistic industrial scenarios and supporting the evaluation of model generalization across multilingual, large-scale codebases.
    To control the experiment cost, we randomly sample 100 instances from SWE-bench Pro stratified by repository.

    \item \textbf{SWE-smith} automatically converts repositories into SWE-bench-like tasks by using LLMs to synthesize bugs. 
    Since SWE-smith contains over 50k instances, we randomly sampled 6k instances to reduce the experiment cost.

\end{itemize}

\subsection{Evaluation Metrics}

Following prior work~\cite{SWEAgent, openhands, nocode-bench}, we report \textbf{Resolved\%} (Resolution Rate) and \textbf{Empty\%} (Empty Patch Rate) as the primary metrics, measuring successful task resolution and invalid final submissions, respectively.
For training instances in SWE-smith~\cite{SWE-smith}, because each instance is sampled only once, \textbf{Resolved\%} also represents the trajectory collection success rate under rejection sampling.
In addition, we report the number of interaction turns (\textbf{\#Turns}), input tokens (\textbf{\#Input}), and output tokens (\textbf{\#Output}) to measure the inference cost and interaction efficiency of agents.
For \appname, \textbf{\#Input} and \textbf{\#Output} aggregate all LLM calls made by both the main agent and the \controller{s}.

\subsection{Baselines}

To evaluate the inference-time effectiveness of \appname, we consider comparing it with existing intervention methods.
To our best knowledge, Wink~\cite{wink} is the only prior method explicitly designed to intervene in agent rollouts.
It periodically invokes an asynchronous LLM-based observer to inspect the ongoing trajectory, detect agent misbehaviors, and inject course-correction guidance prompts back into the agent context.
Since Wink does not provide a replication package and its paper omits several implementation details necessary for a faithful reproduction, such as its prompt templates, we are unable to reproduce it in a reliable and fair manner.
Therefore, we mainly compare \appname against the standard \textbf{direct} rollout baseline without runtime intervention.
Nevertheless, our ablation studies use the core idea of Wink, i.e., making intervention via user prompts, to replace the \textit{Remediation Generation} component, thereby providing additional evidence on how runtime \processcontrol{} contributes to agent performance.

To evaluate the trajectory-level training utility, we construct a controlled comparison: using the same teacher model, the same SWE-smith task set, the same rejection-sampling procedure, and one sampled trajectory per instance, we collect one trajectory set with \appname and another without intervention, and then fine-tune the same student model on each set.
This isolates the effect of \processcontrol{}, as the two settings differ only in whether it is applied during rollout.
Moreover, we also consider a variant using prompt-level intervention, where the three \controller{s} share the same trigger policies and state diagnosis as \appname, but can only append their guidance to the trajectory as user messages, without editing the trajectory or restoring the workspace.
To investigate how prompt-level intervention affects training utility, we design two post-processing methods that make the sampled trajectories of the variant trainable.
\ding{182} \textbf{Intervention Deletion}: it removes all \controller{} messages from the trajectories. 
\ding{183} \textbf{Reasoning Insertion}: it moves the content of each \controller{} message into the thinking segment of the subsequent agent turn.
Finally, we compare against seven representative trained coding models: \textbf{SWE-Gym}~\cite{SWE-Gym}, \textbf{R2E-Gym}~\cite{R2E-Gym}, \textbf{SWE-agent-LM}~\cite{SWE-smith}, \textbf{SWE-GPT}~\cite{SWE-GPT}, \textbf{SEAlign}~\cite{SEAlign}, \textbf{SWE-Dev}~\cite{Swe-dev}, and \textbf{SWE-RL}~\cite{SWE-RL}.
Since these models are trained with different agent scaffolds, action spaces, and interaction formats, directly transferring them to a unified scaffold may introduce confounding factors.
Therefore, we report the results of each model on the scaffold used in its original training or evaluation setup, including OpenHands~\cite{openhands}, R2E-Gym~\cite{R2E-Gym}, SWE-agent~\cite{SWEAgent}, SWE-SynInfer~\cite{SWE-GPT}, and Agentless~\cite{agentless}.
Note that the results of existing models are taken from their original papers.
These models adopt different training and evaluation settings from ours, e.g., data sources and agent scaffolds.
Therefore, the performance differences between them and our models cannot be directly attributed to the mechanisms of \appname, and this comparison only examines whether our models achieve competitive performance.

\begin{table*}[!t]
\centering
\caption{Inference-time effectiveness of \appname on SWE-bench Verified and SWE-bench Pro.}
\begin{adjustbox}{width=\textwidth}
\begin{tabular}{lllcccccc}
\toprule
\textbf{Model} &\textbf{Dataset}  & \textbf{Method} & \textbf{Resolved\%} & \textbf{$p$} & \textbf{Empty\%}   &\textbf{\#Turns}& \textbf{\#Input}& \textbf{\#Output}\\
\midrule
 \multirow{4}{*}{\textbf{Devstral-Small-24B}}&\multirow{2}{*}{\textbf{SWE-bench Verified}}
 & Direct& 55.20\%& - & 4.80\%  &88& 2.51M& 18.7K\\
   && \trajagent &       60.80\% \up{10.14}& 0.005 &       1.00\%  &87& 1.75M \down{30.28}& 14.8K \down{20.86}\\
\cmidrule{2-9}
&\multirow{2}{*}{\textbf{SWE-bench Pro}}
& Direct& 29.00\%& - & 5.00\%  &78& 1.91M& 16.6K\\
&& \trajagent &       33.00\% \up{13.79}& 0.481 &       3.00\%  &93& 1.64M \down{14.14}& 18.6K \up{12.05}\\

\midrule
 \multirow{4}{*}{\textbf{Qwen3.6-27B}}&\multirow{2}{*}{\textbf{SWE-bench Verified}}
 & Direct& 62.80\%& - & 6.20\%  &80& 831K& 11.4K\\
   && \trajagent &       66.40\% \up{5.73}& 0.030 &       3.20\%  &81& 797K \down{4.09}& 11.3K \down{0.88}\\
\cmidrule{2-9}
 &\multirow{2}{*}{\textbf{SWE-bench Pro}}
& Direct&       42.00\%& - &       8.00\%&76& 0.99M& 11.4K\\
   & & \trajagent &       48.00\% \up{14.29}& 0.180 &       0.00\%&79& 1.01M \up{2.02}& 12.0K \up{5.26}\\
\midrule
\multirow{2}{*}{\textbf{GPT-5.4}}&\multirow{2}{*}{\textbf{SWE-bench Pro}}
 & Direct& 46.00\%& - & 0.00\%&17& 0.61M& 13.0K\\
   && \trajagent &       54.00\% \up{17.39}& 0.021 &       0.00\%&20& 0.78M \up{27.87}& 15.7K \up{20.77}\\
\midrule
 \multirow{2}{*}{\textbf{Claude-4.6-Sonnet}}&\multirow{2}{*}{\textbf{SWE-bench Pro}}
 & Direct&       51.00\%& - &       3.00\%&22& 0.93M& 18.7K\\
   && \trajagent &       55.00\% \up{7.84}& 0.454 &       2.00\%&22& 0.97M \up{4.30}& 18.2K \down{2.67}\\
\bottomrule
\end{tabular}
\end{adjustbox}
\label{tab:sampling_effectiveness}
\end{table*}

\subsection{Implementation Details}
\noindent\textbf{\Controller{s}.}
We use mini-SWE-agent~\cite{SWEAgent} as the main coding agent, since it is a popular open-source scaffold widely used in prior works~\cite{live-swe-agent, guo2026eet, zhang2026recap}, and it is the official scaffold to evaluate advanced models on SWE-bench Verified~\cite{swebenchverified} and SWE-bench Pro~\cite{SWEbenchPro}.
We instantiate \textit{TrajReducer}, \textit{GoalMaintainer}, and \textit{PatchReviewer} on top of it to implement \appname.
To reduce the probability of simultaneous \controller{} triggers, we stagger the trigger intervals of the \controller{s}: both the trigger interval and the context-window step size $N$ are set to 8 for \textit{TrajReducer} and to 10 for \textit{GoalMaintainer}. \textit{PatchReviewer} is triggered upon patch submission, with its context-window step size set to 6.
The \controller{} LLMs share the same model, decoding parameters, deployment settings, and retry policy as the corresponding main agent in each experiment.

\noindent\textbf{Model Selection.}
We select two open-source state-of-the-art (SOTA) models with fewer than 32B parameters from the SWE-bench Verified leaderboard, namely Devstral-Small-24B~\cite{devstal_small} and Qwen3.6-27B~\cite{yang2025qwen3}.
These two models serve dual roles: in the inference-time evaluation (RQ1), they act as the main agent models for both \appname and the baseline; in the training-utility evaluation (RQ3), they act as teacher models for sampling trajectories on SWE-smith.
Each model is deployed with vLLM~\cite{vllm} on 4 H100 GPUs.
We additionally use two closed-source SOTA models, i.e., GPT-5.4 and Claude-4.6-Sonnet, in the inference-time evaluation.
We do not use them as teacher models for trajectory collection due to the API cost (about \$9,300) of large-scale rollout sampling and the policy restrictions on using proprietary model outputs for training competing models~\cite{openai_terms, anthropic_output_training_policy}.

\noindent\textbf{Training Recipe.}
For trajectories generated by the teacher models on SWE-smith~\cite{SWE-smith}, under both the \appname and vanilla settings, we apply identical rejection sampling, i.e., retaining only trajectories that successfully resolve the corresponding tasks, to construct the training datasets.
We then perform full-parameter fine-tuning on Qwen3-4B/8B/14B~\cite{yang2025qwen3} using the Llama-Factory~\cite{zheng2024llamafactory} framework on 8 H100 GPUs.
Following prior works~\cite{SWE-Gym, SWE-smith, Swe-lego}, we set the batch size to 8, the learning rate to $5\times10^{-5}$, the maximum number of epochs to 3, the maximum context length to 131,072, use a cosine learning-rate scheduler, and set the warmup ratio to 0.1.

\noindent\textbf{Inference Setup.}
For models trained on trajectories sampled with \appname, we still use mini-SWE-agent as the inference scaffold, because the agent-visible actions in \appname trajectories remain compatible with mini-SWE-agent's action space; runtime-only \controller{} operations such as trajectory editing are not used by the trained models at inference time.
Following prior work~\cite{agentless, R2E-Gym, Swe-master, openhands}, we set the decoding temperature to 0.7 and allow at most 3 retries for sampling failures caused by formatting or runtime errors; the same retry policy is applied to all baselines for fairness.

\section{Result Analysis}

\subsection{RQ1. Effectiveness}

Table~\ref{tab:sampling_effectiveness} reports how \appname improves the inference-time performance of each backbone model on SWE-bench Verified and SWE-bench Pro.
We evaluate the closed-source models only on SWE-bench Pro, since they face saturation on SWE-bench Verified~\cite{openai_swebench_saturation} and may not exhibit significant performance differences.
\appname helps the backbone models improve their resolution rate by 5.73\%--17.39\% relative across all evaluated settings, indicating that runtime \processcontrol{} can effectively improve the inference-time performance of coding agents.
These results demonstrate that \appname can provide effective guidance through interventions that directly edit the trajectory and inject corrective actions.
According to the exact McNemar test, the improvements on SWE-bench Verified are statistically significant for both backbone models.
On SWE-bench Pro, since only 100 instances are sampled, the paired test may lack sufficient statistical power~\cite{card2020little}, so we further examine the stability of the improvements through repeated runs in Section~\ref{sec:repeated_runs}.
Meanwhile, \appname reduces the patch empty rate in nearly all settings, with absolute decreases of 3.00\%--3.80\% on SWE-bench Verified and up to 8.00\% on SWE-bench Pro, indicating that the \controller{s} improve the likelihood of sampling valid trajectories by reducing \processdefect{s}.
In terms of token consumption, \appname reduces input tokens by 4.09\%--30.28\% and output tokens by 0.88\%--20.86\% on SWE-bench Verified, whereas token usage tends to increase on SWE-bench Pro by a comparable margin (up to 27.87\% for input and 20.77\% for output tokens).
This general trend reflects the balance between the irrelevant context pruned by \textit{TrajReducer} and \textit{GoalMaintainer} and the additional reasoning required to solve harder tasks: the pruning dominates on the easier SWE-bench Verified and lowers the token cost, whereas the extra thinking tokens needed for the more complex SWE-bench Pro tend to outweigh the pruning savings.
This trade-off is acceptable, since \appname reduces \processdefect{s} during rollout and improves the overall resolution rate.

\begin{table}[!t]
\centering
\caption{Paired transition analysis of \appname. $U$/$R$ denote unresolved/resolved instances; Recov.\% and Reg.\% are the fractions of $U\rightarrow R$ and $R\rightarrow U$ transitions among source $U$ and $R$ instances, respectively.}
\begin{adjustbox}{width=\columnwidth}
\begin{tabular}{llccccc}
\toprule
\textbf{Dataset} & \textbf{Model} & \textbf{$U\rightarrow R$} & \textbf{Recov.\%} & \textbf{$R\rightarrow U$} & \textbf{Reg.\%} & \textbf{Net} \\
\midrule
\multirow{2}{*}{Verified}
 & Devstral-Small-24B & 60  & 26.8\% & 32  & 11.6\% & +28 \\
 & Qwen3.6-27B & 40  & 21.5\% & 22  & 7.0\%  & +18 \\
\midrule
\multirow{4}{*}{Pro}
   & Devstral-Small-24B & 11  & 15.5\% & 7  & 24.1\% & +4 \\
   & Qwen3.6-27B & 10  & 17.2\% & 4  & 9.5\%  & +6 \\
   & GPT-5.4 & 9  & 16.7\% & 1  & 2.2\% & +8 \\
   & Claude-4.6-Sonnet & 10  & 20.4\% & 6  & 11.8\% & +4 \\
\bottomrule
\end{tabular}
\end{adjustbox}
\label{tab:paired_transition}
\end{table}

To investigate how \appname affects instances that the backbone models originally fail to resolve, we further conduct a paired transition analysis.
Table~\ref{tab:paired_transition} reports instance-level transitions, distinguishing recovered cases, regressions, and resulting net gains.
On SWE-bench Verified, \appname helps the backbone models recover 21.5\%--26.8\% of their originally unresolved instances, while only 7.0\%--11.6\% of originally resolved instances regress to unresolved, yielding net gains of 18--28 resolved tasks.
On SWE-bench Pro, \appname recovers 15.5\%--20.4\% of unresolved instances and regresses 2.2\%--24.1\% of resolved instances, yielding net gains of 4--8 resolved tasks.
These regressions likely arise because runtime \processcontrol{} actively changes the original rollout: in a small subset of already solvable cases, pruning or redirection may remove useful intermediate context.
Nevertheless, \appname achieves positive net gains in every setting across both benchmarks, recovering more instances than it regresses overall. 

\answerRQ{
\appname consistently helps the backbone models improve their inference-time performance, achieving 5.73\%--17.39\% relative improvements in resolution rate across both open-source and closed-source models.
}

\begin{table}[!t]
\centering
\caption{Inference-time ablation results of \appname with Devstral-Small-24B.}
\begin{tabular}{llcc}
\toprule
 & \textbf{Method} & \textbf{Resolved\%} & \textbf{Empty\%} \\
\midrule    

\rowcolor{highlight}\multirow{6}{*}{\rotatebox{90}{Verified}}
 & \trajagent & 60.8\%& 1.0\%\\
 & \hspace{1em} w/o Remediation Generation&        55.4\% \down{8.9}&        7.2\%\\
 & \hspace{1em} w/o State Transition&        55.4\% \down{8.9}&        4.8\%\\
 & \hspace{1em} w/o TrajReducer&        55.6\% \down{8.6}&        6.6\%\\
 & \hspace{1em} w/o GoalMaintainer&        56.2\% \down{7.6}&        9.6\%\\
 & \hspace{1em} w/o PatchReviewer&        55.8\% \down{8.2}&        6.8\%\\

\midrule
\rowcolor{highlight}\multirow{6}{*}{\rotatebox{90}{Pro}}
 & \trajagent & 33.0\% & 3.0\% \\
 & \hspace{1em} w/o Remediation Generation & 29.0\% \down{12.1} & 15.0\%\\
 & \hspace{1em} w/o State Transition & 30.0\% \down{9.1} & 9.0\%\\
 & \hspace{1em} w/o TrajReducer & 31.0\% \down{6.1} & 4.0\%\\
 & \hspace{1em} w/o GoalMaintainer & 25.0\% \down{24.2} & 10.0\%\\
 & \hspace{1em} w/o PatchReviewer & 25.0\% \down{24.2} & 12.0\%\\

\bottomrule
\end{tabular}
\label{tab:ablation_scaffold}
\end{table}

\subsection{RQ2. Ablation}

We construct five ablation variants by separately removing the \textit{Remediation Generation} design, the \textit{State Transition} design, and each of the three \controller{s}.
In the variant without \textit{Remediation Generation}, we replace \appname's direct trajectory-edit mechanism with appended user prompts, yielding a soft prompt-level remediation strategy similar to prior work~\cite{wink}.
In the variant without \textit{State Transition}, we apply trajectory edits without restoring the workspace, causing the agent to continue from a state that may be inconsistent with the edited history of files and command outputs.
We evaluate all variants on SWE-bench Verified and SWE-bench Pro using Devstral-Small-24B. Its relatively long and exploratory rollouts expose \processdefect{s} more frequently, making the contribution of each ablated component easier to observe.

As shown in Table~\ref{tab:ablation_scaffold}, removing \textit{Remediation Generation} relatively reduces the resolution rate by 8.88\%--12.12\%, indicating that enforcing corrections through trajectory editing is more effective than prompting an agent that may ignore or inadequately follow the feedback.
Removing \textit{State Transition} causes a relative drop of 8.88\%--9.09\%, showing that synchronizing the workspace with the edited trajectory is essential.
The remaining three variants disable one \controller{} at a time.
Removing any \controller{} consistently degrades performance, with relative drops of 7.57\%--8.55\% on SWE-bench Verified and 6.06\%--24.24\% on SWE-bench Pro.
The broadly comparable degradation across the three variants suggests that each \controller{} contributes nontrivially to the overall effectiveness of \appname, consistent with the practical relevance of the targeted defects.
Meanwhile, the patch empty rate increases in every ablated variant. In particular, removing \textit{GoalMaintainer} yields the highest patch empty rate of 9.60\% on SWE-bench Verified.
Rollouts that drift away from the task objective tend to exhaust the interaction budget without producing a valid patch, which cannot be remedied by \textit{PatchReviewer} at submission time.

\answerRQ{
Both \appname's core designs (\textit{Remediation Generation} and \textit{State Transition}) and its three \controller{s} contribute to its effectiveness, as removing any of them reduces inference-time resolution rates by 6.06\%--24.24\% across SWE-bench Verified and SWE-bench Pro.
}

\subsection{RQ3. Training Utility}
\begin{table}[!t]
\centering
\caption{Successful trajectories collected on SWE-smith under direct rollout and \appname. \#Success is the number of resolved trajectories retained after rejection sampling.}
\begin{adjustbox}{width=\columnwidth}
\begin{tabular}{llcccc}
\toprule
\textbf{Model}& \textbf{Method}& \textbf{\#Success}& \textbf{$\Delta$}&\textbf{Resolved\%}& \textbf{\#Turns} \\
\midrule
\multirow{2}{*}{Devstral-Small-24B}& Direct& 2,843& &47.38\%& 67\\
& +\appname& 3,497& \plusabs{654}&58.28\% \up{23.01}& 69\\
\midrule
\multirow{2}{*}{Qwen3.6-27B}& Direct& 3,636& &60.60\%& 48\\
& +\appname& 4,075& \plusabs{439}&67.92\% \up{12.08}& 49\\
\bottomrule
\end{tabular}
\end{adjustbox}
\label{tab:data_change}
\end{table}

Beyond the inference-time benefits, the trajectories produced by \appname can also serve as supervision data, so we examine whether they provide better training utility than those from direct rollout.
We use each teacher model to sample one trajectory per instance on SWE-smith under both direct rollout and \appname, and apply the identical rejection sampling to retain only the successful trajectories as training data.
We first compare the number of trajectories collected under the two settings.
As shown in Table~\ref{tab:data_change}, \appname resolves more SWE-smith instances and thus retains more successful trajectories, raising the trajectory collection success rate from 47.38\% to 58.28\% with Devstral-Small and from 60.60\% to 67.92\% with Qwen3.6.
This yields 654 and 439 additional training trajectories, respectively, providing a larger pool of supervision data for fine-tuning.

\begin{table}[!t]
\centering
\caption{Training utility of trajectories sampled under \appname.}
\begin{adjustbox}{width=\columnwidth}
\begin{tabular}{cllcc}
\toprule
 & \multirow{2}{*}{\textbf{Teacher}} & \multirow{2}{*}{\textbf{Method}} & \textbf{SWE-bench Verified}& \textbf{SWE-bench Pro}\\
\cmidrule(lr){4-4}\cmidrule(lr){5-5}
 &  &  & \textbf{Resolved\%} & \textbf{Resolved\%} \\
\midrule
\multirow{6}{*}{\rotatebox{90}{\textbf{Qwen3-4B}}}
  & - & Base     & 3.4\%  & 0.0\%\\
\cmidrule(lr){2-5}
  & \multirow{2}{*}{Devstral-Small-24B}  & Direct      & 23.0\% & 2.0\%\\
  &                                     & +\appname & 25.4\% \up{10.43} & 4.0\%\up{100.00}\\
\cmidrule(lr){2-5}
  & \multirow{2}{*}{Qwen3.6-27B}         & Direct      & 12.4\% & 3.0\%\\
  &                                     & +\appname & 16.4\% \up{32.26} & 6.0\% \up{100.00}\\

\midrule
\multirow{6}{*}{\rotatebox{90}{\textbf{Qwen3-8B}}}
  & - & Base     & 4.4\%  & 0.0\%\\
\cmidrule(lr){2-5}
  & \multirow{2}{*}{Devstral-Small-24B}  & Direct      & 28.8\% & 6.0\%\\
  &                                     & +\appname & 32.8\% \up{13.89} & 8.0\% \up{33.33}\\
\cmidrule(lr){2-5}
  & \multirow{2}{*}{Qwen3.6-27B}         & Direct      & 21.0\% & 6.0\%\\
  &                                     & +\appname & 26.6\% \up{26.67} & 9.0\% \up{50.0}\\

\midrule
\multirow{6}{*}{\rotatebox{90}{\textbf{Qwen3-14B}}}
  & - & Base     & 9.0\%  & 0.0\%\\
\cmidrule(lr){2-5}
  & \multirow{2}{*}{Devstral-Small-24B}  & Direct      & 35.6\% & 11.0\%\\
  &                                     & +\appname & 44.8\% \up{25.84} & 15.0\%\up{36.36}\\
\cmidrule(lr){2-5}
  & \multirow{2}{*}{Qwen3.6-27B}         & Direct      & 31.2\% & 10.0\%\\
  &                                     & +\appname & 36.6\% \up{17.31} & 13.0\%\up{30.00}\\

\bottomrule
\end{tabular}
\end{adjustbox}
\label{tab:training_effectiveness}
\end{table}

We then fine-tune student models on the collected trajectories and compare training on \appname trajectories with training on trajectories from direct rollout.
As shown in Table~\ref{tab:training_effectiveness}, \appname achieves 10.43\%--32.26\% and 30.00\%--100.00\% relative improvements in resolution rate on SWE-bench Verified and SWE-bench Pro, respectively.
Such improvement may stem from two aspects.
First, \appname collects a larger number of more successful training trajectories, as shown above.
Second, \appname produces higher-quality and naturally trainable supervision, since it removes \processdefect{s} via direct trajectory edits, and injects each correction as agent-visible actions in the native action space.
Together with workspace restoration, this process produces corrected rollouts that remain valid, environment-consistent, single-agent trajectories aligned with the inference-time format.

\appname consistently improves all student scales (4B/8B/14B) and both teachers, with an absolute gain of up to 9.2\% on Qwen3-14B.
Students trained from Devstral-Small-24B generally outperform those trained from Qwen3.6-27B, although the latter achieves stronger inference-time performance.
One possible explanation is that Qwen3.6-27B resolves tasks with far fewer interaction turns and shorter outputs (e.g., 48 vs. 67 turns on SWE-smith), relying more on internal reasoning that is difficult for small students to reproduce.
In contrast, Devstral-Small-24B exposes more explicit intermediate behaviors such as exploration and validation in its trajectories, providing richer and more imitable supervision signals.
These results demonstrate that the benefits of \processcontrol{} can be transferred to student models through fine-tuning.

\begin{table}[!t]
\centering
\caption{Comparison between \appname and simpler alternatives on SWE-bench Verified, with Devstral-Small-24B as the teacher and Qwen3-14B as the student.}
\begin{adjustbox}{width=\columnwidth}
\begin{tabular}{lcccccc}
\toprule
\textbf{Method} & \textbf{Resolved\%} & \textbf{Imp.} & \textbf{$p$} & \textbf{Empty\%} & \textbf{\#Turns} & \textbf{\#Tokens} \\
\midrule
Direct                & 34.0\% & \up{11.76} & 0.049 & 25.4\% & 117 & 4.54M \\
Intervention Deletion & 31.8\% & \up{19.50} & 0.003 & 31.4\% & 126 & 5.18M \\
Reasoning Insertion   & 35.2\% & \up{7.95}  & 0.223 & 28.6\% & 126 & 5.19M \\
\midrule
\appname              & 38.0\% & -          & -     & 18.0\% & 110 & 3.78M \\
\bottomrule
\end{tabular}
\end{adjustbox}
\label{tab:alternatives}
\end{table}

To validate the necessity of the full intervention mechanism for training utility, we compare the \remediation{} generation and state transition of \appname with prompt-level intervention, whose trajectories are made trainable by two post-processing methods, i.e., Intervention Deletion and Reasoning Insertion.
We use Devstral-Small-24B as the teacher and Qwen3-14B as the student, the pair that achieves the best performance in Table~\ref{tab:training_effectiveness}.
We first sample trajectories on the 6k SWE-smith instances under prompt-level intervention, obtaining 2,931 successful trajectories.
This is far fewer than the 3,497 successful trajectories collected under \appname, further demonstrating the advantage of \appname in sampling successful trajectories.
Then, we intersect the instance IDs of the successful trajectories sampled by prompt-level intervention, direct rollout, and \appname, yielding 2,248 matched instances for a controlled comparison, and apply the two post-processing methods to the corresponding prompt-level trajectories to make them trainable.
All rollouts share the same inference setup and interaction budget, i.e., a maximum of 250 turns, and each student is fine-tuned on the 2,248 trajectories with the identical training recipe.

As shown in Table~\ref{tab:alternatives}, \appname achieves the highest resolution rate of 38.0\% and the lowest patch empty rate of 18.0\%, while requiring the fewest interaction turns, indicating that \appname trajectories help student models reduce \processdefect{s}.
Intervention Deletion even underperforms direct rollout, which may be because deleting the \controller{} messages leaves the agent's subsequent behavior change unexplained, while the defective steps that triggered the intervention remain in the trajectory.
Reasoning Insertion partially recovers the training utility, since expressing the guidance as the agent's own reasoning alleviates the train--test mismatch, which is consistent with the natural remediation requirement of \appname.
According to the exact McNemar test, \appname significantly outperforms direct rollout ($p=0.049$) and Intervention Deletion ($p=0.003$).
Although \appname shows no significant difference from Reasoning Insertion in resolution rate ($p=0.223$), it reduces the average token consumption per instance from 5.19M to 3.78M, indicating a more efficient student model.
These results demonstrate that the training trajectories produced by \appname for the same set of instances are of higher quality than those produced with simple post-processing of prompt-level intervention.
It is also worth noting that \appname produces 19.3\% more successful trajectories than the prompt-level intervention.

\begin{table}[!t]
\centering
\caption{Comparison with existing trained coding agents on SWE-bench Verified.}
\begin{adjustbox}{width=\columnwidth}
\begin{tabular}{lllcc}
\toprule
\textbf{Model} & \textbf{Data Size}& \textbf{Scaffold}& \textbf{Training}& \textbf{Resolved\%} \\
\midrule
\multicolumn{5}{c}{\cellcolor{highlight} \textbf{Parameters=7B}} \\
\midrule
SWE-Gym-7B& 491& OpenHands& SFT& 10.6\\
R2E-Gym-7B& 3.3k& R2E-Gym& SFT&19.0\\
SWE-Dev-7B& 19.3k& OpenHands&  RL&     23.4\\
SWE-agent-LM-7B& 2.4k& SWE-agent& SFT& 15.2\\
SWE-GPT-7B& -& SWE-SynInfer&  SFT&   18.2\\
SEAlign-7B& -& OpenHands& SFT+RL& 18.6\\
\midrule
\multicolumn{5}{c}{\cellcolor{highlight} \textbf{Parameters=14B}} \\
\midrule
SWE-Gym-14B& 491& OpenHands& SFT& 16.4\\
R2E-Gym-14B& 3.3k& R2E-Gym&  SFT&    26.8\\
SEAlign-14B& -& OpenHands&  SFT+RL&    21.8\\
\midrule
\multicolumn{5}{c}{\cellcolor{highlight} \textbf{Parameters$\ge$32B}} \\
\midrule
SWE-Gym-32B& 491& OpenHands& SFT& 20.6\\
R2E-Gym-32B& 3.3k& R2E-Gym& SFT& 34.4\\
SWE-Dev-32B& 19.3k& OpenHands&  RL&   36.6\\
SWE-agent-LM-32B& 5k& SWE-agent& SFT& 40.2\\
SWE-RL-70B& 11M& Agentless&  RL&   41.0\\
SWE-GPT-72B& -& SWE-SynInfer&  SFT&   28.8\\
\midrule
\multicolumn{5}{c}{\cellcolor{highlight} \textbf{Ours}} \\
\midrule
\appname-8B & \multirow{4}{*}{4.2k} & \multirow{4}{*}{mini-SWE-agent} & \multirow{4}{*}{SFT} &  33.2 \\
\hspace{1em} +TTS@8 & & &  & 41.6  \\
\appname-14B  & & & & 44.8   \\
\hspace{1em} +TTS@8 & & &   & 51.8   \\
\bottomrule
\end{tabular}
\end{adjustbox}
\label{tab:compare_baseline}
\end{table}

To further demonstrate the training utility of \appname, we merge successful trajectories sampled under \appname from the two teachers and deduplicate them at the instance level. 
When both teachers solve the same instance, we randomly retain one trajectory, yielding a mixed training set of 4.2k trajectories.
On this set, we fine-tune Qwen3-8B/14B, denoted as \appname-8B/14B, and compare them with existing training-based coding agents in Table~\ref{tab:compare_baseline}.
Despite this small training budget, \appname-8B reaches 33.2\%, outperforming all listed baselines below 32B parameters.
\appname-14B reaches 44.8\%, surpassing all listed baselines with up to 72B parameters.
These results show that the student models trained on trajectories sampled under \appname achieve competitive performance with only 4.2k training data.
To explore the capability boundary of \appname-8B/14B, we further apply test-time scaling (TTS@8), which independently samples 8 rollouts per instance and employs DeepSeek-V4-Flash~\cite{deepseekai2026deepseekv4} as a judge to select the best patch~\cite{rubric}.
Under TTS@8, \appname-8B and \appname-14B improve to 41.6\% and 51.8\%, respectively. These results indicate that \appname-8B/14B retain headroom under stronger inference-time search, which may motivate future optimization such as reinforcement learning~\cite{tang2025optimizing, chow2025inference}.

\answerRQ{
Trajectories sampled under \appname provide stronger training supervision, relatively improving student resolution rates by 10.43\%--32.26\% and 30.00\%--100.00\% on SWE-bench Verified and Pro, respectively.
Under matched instances, trajectories sampled under \appname train more efficient student models than those sampled under prompt-level intervention with either post-processing method.
}

\section{Discussion}

\subsection{Data Scaling Law}
\label{sec:data_scaling}

\begin{figure}
    \centering
    \includegraphics[width=0.8\linewidth]{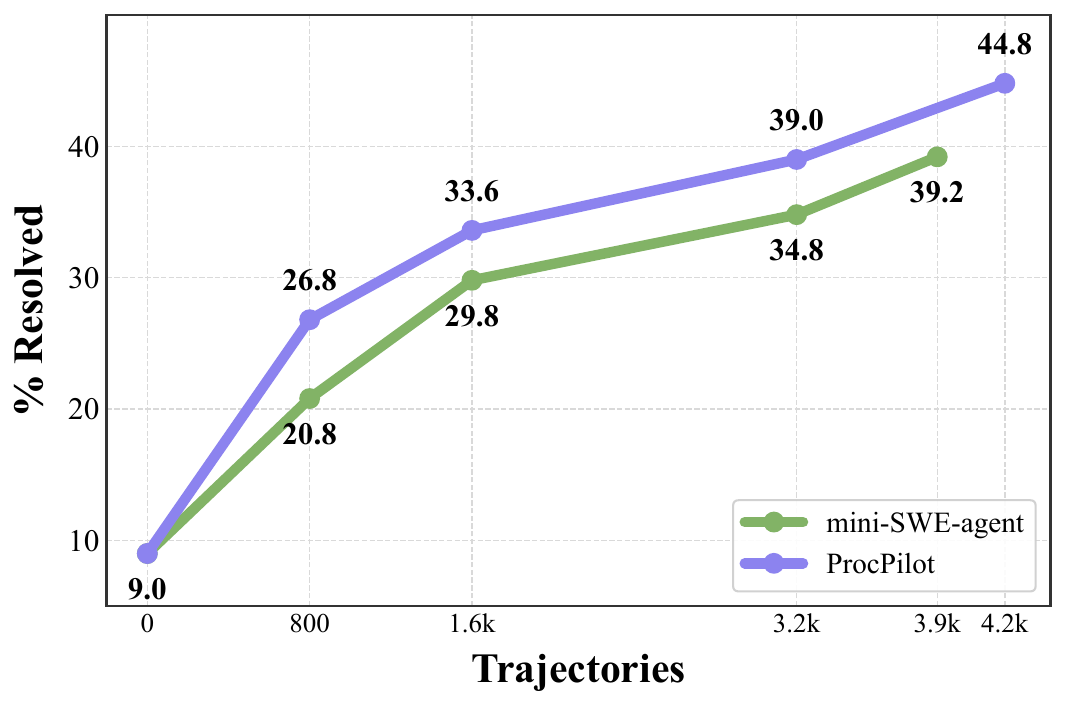}
    \caption{Resolution rates of Qwen3-14B fine-tuned on varying numbers of trajectories.}
    \label{fig:data_scaling}
\end{figure}

To examine how trajectory quality interacts with data scale, we follow the same procedure as in RQ3 to construct the mixed trajectory sets for mini-SWE-agent and \appname.
We independently shuffle each set and fine-tune Qwen3-14B on the first $k$ trajectories of each shuffled set, as shown in Figure~\ref{fig:data_scaling}.
Different from the controlled comparison in Table~\ref{tab:alternatives}, the two subsets at each scale are not restricted to the same instances, so this analysis complements RQ3 from the perspective of data scale.
The two curves end at different scales since the identical rejection sampling retains 3.9k successful trajectories for mini-SWE-agent and 4.2k for \appname.
Both settings scale with diminishing returns, while \appname stays consistently above mini-SWE-agent with a stable gap of 3.8\%--6.0\% at matched scales.
Notably, the student trained on 3.2k \appname trajectories already nearly matches the one trained on all 3.9k mini-SWE-agent trajectories (39.0\% vs. 39.2\%), saving about 18\% of the training data.
Consistent with Table~\ref{tab:alternatives}, the persistent advantage under equal data sizes further confirms that the advantage of \appname stems from trajectory quality rather than merely a larger data scale, and is not closed by simply accumulating more data within the studied scale.
Moreover, neither curve saturates yet, implying that scaling up high-quality trajectories remains a promising direction for further improvement.

\subsection{Reliability of Workspace Restoration}
\label{sec:restore_reliability}

\begin{table}[!t]
\centering
\caption{Manual inspection results of workspace restoration.}
\begin{adjustbox}{width=\columnwidth}
\begin{tabular}{lcccc}
\toprule
\textbf{Benchmark} & \textbf{\#Interventions} & \textbf{\#Success} & \textbf{\#Failed} & \textbf{Success\%} \\
\midrule
SWE-bench Verified & 62  & 59  & 3 & 95.2\% \\
SWE-bench Pro      & 64  & 58  & 6 & 90.6\% \\
\midrule
Total              & 126 & 117 & 9 & 92.9\% \\
\bottomrule
\end{tabular}
\end{adjustbox}
\label{tab:restore}
\end{table}

\appname relies on the LLM-generated restore command $r_t$ to keep the workspace consistent with the edited trajectory.
To assess the reliability of workspace restoration, we randomly sample 50 instances, 25 each from SWE-bench Verified and Pro, from the rollouts of Devstral-Small-24B under \appname in RQ1, covering all 126 interventions, and manually inspect them.
For each intervention, we manually check whether executing $r_t$ actually restores the workspace to a state consistent with the edited trajectory $\tau'_t$, i.e., whether the repository changes made by the removed steps are fully undone.
We mark an intervention as failed if the workspace is inconsistent with $\tau'_t$ after executing $r_t$, including the cases where the removed steps require no restoration but $r_t$ erroneously modifies the repository.
Two authors independently inspect all interventions, achieving a Cohen's kappa of 0.897, and a third author arbitrates the disagreements.
As shown in Table~\ref{tab:restore}, restoration succeeds in 117 of the 126 interventions, yielding a success rate of 92.9\%.
These results indicate that the LLM-generated restore commands keep the workspace consistent with the edited trajectory in most cases.

\subsection{Stability on SWE-bench Pro}
\label{sec:repeated_runs}

\begin{table}[!t]
\centering
\caption{Repeated runs' results on SWE-bench Pro subset.}
\begin{adjustbox}{width=\columnwidth}
\begin{tabular}{llccccc}
\toprule
\textbf{Model} & \textbf{Method} & \textbf{Run 1} & \textbf{Run 2} & \textbf{Run 3} & \textbf{Mean} & \textbf{Std} \\
\midrule
\multirow{2}{*}{Devstral-Small-24B}
 & Direct   & 29.00\% & 27.00\% & 25.00\% & 27.00\% & 2.00 \\
 & \appname & 33.00\% & 33.00\% & 29.00\% & 31.67\% \up{17.28} & 2.31 \\
\midrule
\multirow{2}{*}{Qwen3.6-27B}
 & Direct   & 42.00\% & 44.00\% & 42.00\% & 42.67\% & 1.15 \\
 & \appname & 48.00\% & 51.00\% & 47.00\% & 48.67\% \up{14.06} & 2.08 \\
\midrule
\multirow{2}{*}{GPT-5.4}
 & Direct   & 46.00\% & 45.00\% & 41.00\% & 44.00\% & 2.65 \\
 & \appname & 54.00\% & 53.00\% & 55.00\% & 54.00\% \up{22.73} & 1.00 \\
\midrule
\multirow{2}{*}{Claude-4.6-Sonnet}
 & Direct   & 51.00\% & 53.00\% & 52.00\% & 52.00\% & 1.00 \\
 & \appname & 55.00\% & 59.00\% & 56.00\% & 56.67\% \up{8.97} & 2.08 \\
\bottomrule
\end{tabular}
\end{adjustbox}
\label{tab:repeated_runs}
\end{table}

To examine the stability of the improvements, we repeatedly run each backbone model three times on SWE-bench Pro with the same setup as RQ1, and report the mean and standard deviation of the resolution rates in Table~\ref{tab:repeated_runs}.
\appname improves the resolution rate of all four backbone models in every run, with relative improvements of 8.97\%--22.73\% in the mean resolution rate.
These results indicate that the improvements of \appname on SWE-bench Pro consistently exist across repeated runs, demonstrating its stability.

\subsection{Threats to Validity}
\noindent\textbf{Internal Validity.}
\textit{Hyperparameter settings.}
The effectiveness of \appname may be affected by the hyperparameters of the \controller{s}, such as the trigger intervals and context-window step sizes.
To mitigate this threat, we fix them across all experiments, and the consistent trends observed across different benchmarks and backbone models indicate that our conclusions are not tied to specific configurations.
We plan to conduct a sensitivity analysis of these hyperparameters in future work.

\noindent\textbf{External Validity.}
\textit{Agent scaffold.}
We conduct experiments mainly on the mini-SWE-agent, since it is the official scaffold for evaluating advanced models on the SWE-bench leaderboards.
However, \appname is designed to be scaffold-agnostic, as it interacts with the main agent only through the four-component \controller{} interface, which makes \appname readily transferable to other open-source scaffolds.
\textit{Instantiated \Controller{s}.}
We instantiate \appname with only three \controller{s}, which may not cover all \processdefect{s} in agent rollouts.
However, these three defects are among the prevalent and representative ones reported by prior empirical studies on agent trajectories~\cite{traj_empirical, liu2025empirical}, and the four-component abstraction of \appname allows new \controller{s} to be plugged in for other defects without modifying the framework.

\section{Related Work}

\subsection{Agent Failures and Recovery}

Despite their progress, coding agents remain prone to failures during long-horizon execution.
Prior empirical studies analyze execution trajectories and identify recurring failure modes, such as redundant exploration and unvalidated submission~\cite{traj_empirical, majgaonkar2025understanding, chen2025beyond, liu2025empirical}.
Following these taxonomies, automated diagnosis frameworks, including TRAIL~\cite{Trail}, AgentRx~\cite{barke2026agentrx}, TraceGraph~\cite{Nian2026TraceGraph}, and CodeTracer~\cite{li2026codetracer}, structure lengthy execution logs and use LLM-based judges to localize critical failure steps.
Recent intervention methods further introduce runtime monitoring or recovery mechanisms.
For example, AgentSpec~\cite{wang2025agentspec} specifies trigger-based rules to harden agent safety, while Wink~\cite{wink} recovers from coding-agent misbehaviors by injecting corrective prompts.

Different from these methods, \appname realizes runtime \processcontrol{} through workspace-synchronized, agent-native trajectory edits, making corrections effective while preserving rollout trainability and state consistency.
This design allows pluggable \controller{s} to address diverse \processdefect{s}, improving both task resolution and the training utility of sampled trajectories.

\subsection{Agentic Issue Resolution}

The rapid advancement of LLMs has enabled agents to resolve repository-level software issues by generating patches from issue descriptions~\cite{jiang2025agentic, swebench, liu2024large}.
According to prior studies~\cite{jiang2025agentic}, existing techniques can be broadly categorized into \textbf{agent-based} and \textbf{workflow-based}.
\textbf{Agent-based} techniques~\cite{SWEAgent, openhands, AutoCodeRover, SpecRover}, such as SWE-agent~\cite{SWEAgent} and OpenHands~\cite{openhands}, equip LLM agents with tools for code navigation, editing, and execution, allowing them to autonomously explore the repository and iteratively refine patches based on environmental feedback.
Recent works further enhance such agents through runtime self-evolution~\cite{live-swe-agent, SE-Agent}.
Meanwhile, the emergence of terminal-native coding agents, including Claude Code~\cite{anthropic2026claudecode} and Codex CLI~\cite{openai2026codexcli}, reflects a broader shift toward CLI-based agent-computer interfaces.
In contrast, \textbf{workflow-based} techniques, such as Agentless~\cite{agentless} and PatchPilot~\cite{PatchPilot}, decompose issue resolution into predefined stages such as localization, patch generation, and validation, improving stability and reproducibility through structured pipelines.

However, both categories focus on designing the action space and predefined workflow of agents, while runtime diagnosis and recovery of trajectory-level \processdefect{s} remain underexplored.
\appname complements them by wrapping existing scaffolds with runtime \controller{s} that monitor and correct \processdefect{s} during rollouts.

\section{Conclusion}
This paper presented \appname, a runtime \processcontrol{} framework that corrects \processdefect{s} during agent rollouts before they propagate into final failures.
It designs pluggable \controller{s} built around a unified triggering--diagnosis--\remediation{} loop, where each remediation directly edits the trajectory while staying in the agent's native action space and restoring an environment-consistent workspace.
\appname brings benefits both at inference time and for training.
As a plug-and-play enhancement, it relatively improves open- and closed-source models by 5.73\%--17.39\% on SWE-bench Verified and SWE-bench Pro.
As a data synthesis method, its trajectories improve fine-tuned students by 10.43\%--32.26\%, with \appname-8B/14B reaching 33.2\%/44.8\% using only 4.2k trajectories.
These results suggest runtime \processcontrol{} as a practical path toward more reliable coding agents, and point to future agent systems that can actively monitor, repair, and learn from their own execution processes.

\section*{Data Availability}
Our replication package is available at \url{https://github.com/ZhonghaoJiang/ProcPilot}.

\balance
\bibliographystyle{IEEEtran}
\bibliography{reference}

\end{document}